\documentclass{article}

\usepackage[preprint]{neurips_2026}
\usepackage{graphicx}
\usepackage{tikz}
\usepackage[absolute,overlay]{textpos}
\usepackage{tcolorbox}
\usepackage{array}
\usepackage{multirow}
\usepackage{xcolor}
\usepackage{fontawesome5}
\usepackage{hyperref} 
\usepackage{fontawesome5}

\definecolor{academicblue}{RGB}{0, 51, 102} % Deep navy/royal blue
\AddToHook{shipout/before}{%
  \pdfpageattr{/Group<</S/Transparency /I true /CS/DeviceRGB>>}%
}

\usepackage[table]{xcolor} % Required for row coloring
\usepackage{booktabs}
\usepackage{graphicx}

\definecolor{tabletint}{RGB}{242, 246, 250} 
\definecolor{academicblue}{RGB}{0, 51, 153} % Matching your header links

\usepackage[utf8]{inputenc}
\usepackage[T1]{fontenc}
\usepackage{microtype}

\usepackage{hyperref}
\usepackage{url}

\usepackage{amsfonts}
\usepackage{nicefrac}
\usepackage{siunitx}

\usepackage{booktabs}
\usepackage{multirow}
\usepackage{makecell}
\usepackage{threeparttable}
\usepackage{adjustbox}
\usepackage{tabularx}
\usepackage{graphicx}
\usepackage{array}
\usepackage[table]{xcolor}
\usepackage{colortbl}
\usepackage{soul}
\usepackage{tikz}
\usepackage{amsmath}
\usepackage[table]{xcolor}
\usepackage{amsmath, amsthm, amsfonts}

\usepackage{empheq}
\usepackage{tcolorbox}
\usepackage{titletoc}
\usepackage{algorithmic}
\usepackage{algorithm}

\newcolumntype{Y}{>{\centering\arraybackslash}X}

\definecolor{lightgray}{gray}{0.95}
\definecolor{headbg}{RGB}{245,247,250}
\definecolor{subheadbg}{RGB}{250,251,253}
\definecolor{groupbg}{RGB}{248,249,251}
\definecolor{nacol}{RGB}{150,150,150}
\definecolor{bestgray}{gray}{0.90}
\definecolor{best}{RGB}{198,239,206}
\definecolor{second}{RGB}{226,239,218}
\definecolor{head}{RGB}{245,246,250}
\definecolor{subhead}{RGB}{250,250,252}
\definecolor{light}{RGB}{248,249,251}

\definecolor{pastelorange}{RGB}{232,150,75}
\definecolor{pastelblue}{RGB}{70,145,210}

\tcbuselibrary{skins}
\usepackage{titlesec}
\usepackage[labelfont=bf, font=small, labelsep=period]{caption}
\usepackage[absolute,overlay]{textpos}
\usepackage{microtype} 
\usepackage{listings}

\usepackage{xspace,amssymb}
\usetikzlibrary{arrows.meta,positioning,fit,backgrounds}
\newcommand{\ours}{RSIGraph\xspace}

\definecolor{DeepIndigo}{RGB}{10, 20, 100}
\definecolor{ElectricCyan}{RGB}{0, 220, 255}
\definecolor{NeonYellow}{RGB}{255, 230, 0}
\definecolor{VividRed}{RGB}{220, 20, 10}
\definecolor{DarkCrimson}{RGB}{110, 0, 5}
\definecolor{caspianbg}{RGB}{248, 250, 255} 

\hypersetup{
    colorlinks=true,
    linkcolor=DeepIndigo,
    citecolor=DeepIndigo,
    urlcolor=ElectricCyan
}

\titleformat{\section}
  {\normalfont\Large\bfseries\color{DeepIndigo}}{\thesection}{1em}{}
\titleformat{\subsection}
  {\normalfont\large\bfseries\color{DeepIndigo!80}}{\thesubsection}{1em}{}

\begin{document}

% --- PROFESSIONAL LETTERHEAD HEADER ---
\begin{center}
    \vspace*{-1.2cm}
    \begin{minipage}[c]{0.25\linewidth}
        % REDUCED LOGO SIZE: Adjusted height from 1.1cm to 0.85cm
        \includegraphics[height=0.85cm]{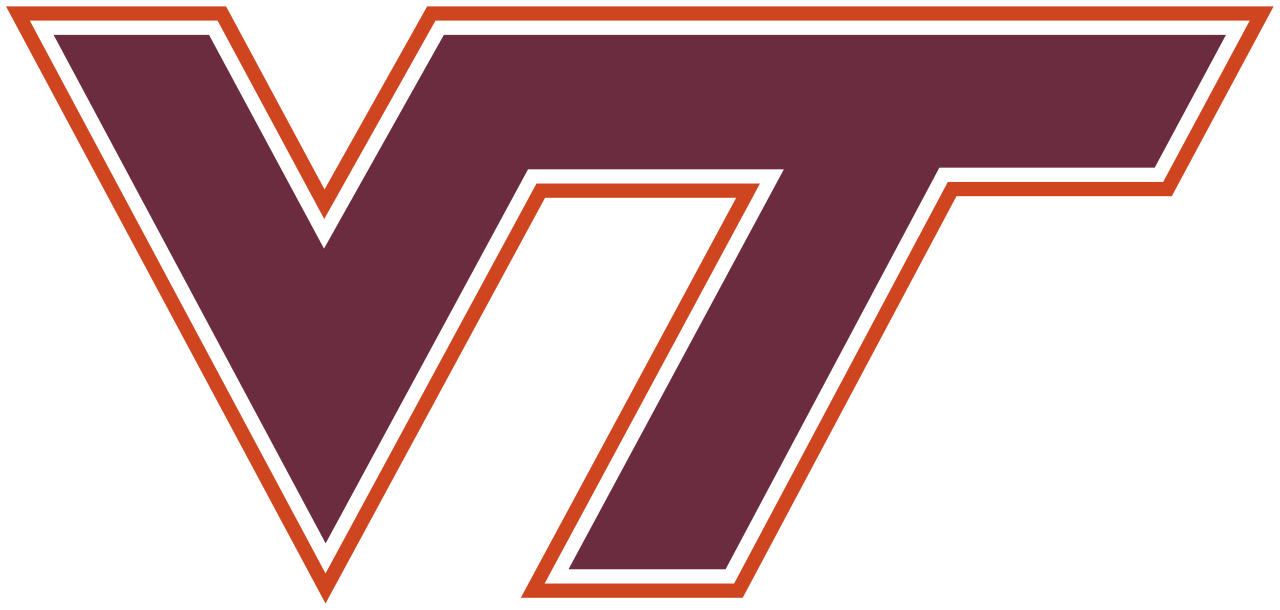}
    \end{minipage}%
    \begin{minipage}[c]{0.5\linewidth}
        \centering
        \footnotesize\textcolor{gray!70}{Preprint \\ \today }
    \end{minipage}%
    \begin{minipage}[c]{0.25\linewidth}
        \hfill 
    \end{minipage}
    
    \vspace{0.25cm}
    {\color{DeepIndigo!20}\rule{\linewidth}{0.6pt}}
    
    % REDUCED GAP: Adjusted space between line and title from 0.8cm to 0.4cm
    \vspace{0.4cm}
\end{center}

% --- THE TITLE BLOCK ---
\begin{center}
{\LARGE \bfseries
RSIGraph: A Recursively Self-Improving Planner for Scalable Graph Reasoning\\
\par}

\vspace{0.25cm}

{\large Amal Alamri$^{1}$, Jiaming Cui$^{1}$\\}
\vspace{0.05cm}
{$^{1}$\texttt{Virginia Tech, Blacksburg, VA}\\}
{\small
\texttt{\{amal414, jiamingcui\}@vt.edu}\\}

\vspace{0.15cm}

%{\small \faGithub \quad \href{https://github.com/RobinTian-7/QueenBeePlanner}%%{\textcolor{academicblue}{\texttt{https://github.com/RobinTian-7/QueenBeePlanner}}}}

\vspace{0.5cm}
\end{center}

\renewenvironment{abstract}{\noindent\ignorespaces}{\par}

% 4. BESPOKE ABSTRACT SIDEBAR
\begin{center}
\begin{tcolorbox}[
    enhanced,
    colback=caspianbg,
    colframe=gray!5,
    arc=0mm,
    outer arc=0mm,
    width=\linewidth,
    left=4mm,
    right=4mm,
    top=3mm,
    bottom=3mm,
    boxrule=0pt,
    borderline west={2.5pt}{0pt}{DeepIndigo!90!ElectricCyan}, 
    before skip=10pt,
    after skip=20pt
]
%\small\textbf{Abstract}
Large language models (LLMs) have demonstrated strong capabilities in mathematical reasoning, yet graph algorithmic tasks remain challenging, particularly as graph size and topological complexity increase. A natural approach is to partition a graph into subgraphs and distribute the resulting reasoning subtasks across a multi-agent system. However, the effectiveness of this divide-and-conquer strategy depends critically on graph partitioning and task decomposition. The structural information needed for reasoning varies with both the graph topology and the query, making a single fixed decomposition strategy poorly suited to diverse tasks. To address this challenge, we propose \ours, a recursively self-improving planner that refines explicit agent skills for graph partitioning through execution feedback. Specifically, the planner produces task-aware partitions, decomposes the original problem into subgraph-specific questions, and assigns these questions to specialized agents for local reasoning. A master agent then combines their outputs with inter-subgraph information to reconstruct the final solution. Through successive rounds of skill evolution, \ours improves how reasoning is organized, reducing the burden on individual agents while preserving the structural relationships required for global inference. Extensive experiments show that \ours consistently outperforms existing methods across diverse tasks and scales, especially on larger instances where direct end-to-end reasoning is less reliable.
\end{tcolorbox}
\end{center}

\vspace{0.1cm}

{\small\noindent\textbf{Keywords:} Multi-agent Systems, Graph Reasoning, Graph Partitioning, Recursive Self-Improvement, Planning Agents\par}

\section{Introduction}\label{sec:introduction}

Graphs provide a natural representation of relationships between entities~\cite{r23,r24,anand2024h2abm,cui2024modeling,cui2025identifying}. Many real-world problems, such as infectious disease modeling~\cite{cui2026bridging,venkatesh2026physicsagentabm,chopra2023differentiable}, supply chain optimization~\cite{yaakoubi2022learning}, and urban infrastructure surveillance~\cite{tabassum2021actionable,tabassum2021efficient}, can be modeled as graphs, where the objective is to reason over structural dependencies among entities rather than treat instances independently. Graph algorithm reasoning has therefore become central to numerous domains, including social network analysis~\cite{r6,r7}, bioinformatics~\cite{r44}, and knowledge graph inference~\cite{r8,r9,r10}. Over the years, a wide range of specialized architectures have been proposed~\cite{r26,r27} to tackle these tasks. While these models achieve strong performance, they often suffer from limited generalization and usability~\cite{r28,r29}: achieving state-of-the-art results typically requires task-specific designs such as tailored preprocessing pipelines and decoders, which make them less flexible and harder to adapt. This limits their applicability when task formulations, graph characteristics, or supervision settings vary across datasets and applications.

Recently, large language models (LLMs) have shown impressive capabilities in natural language interaction, interpretability, and generalization across diverse mathematical tasks~\cite{r11,r12,fatemi2024talk,r14,r15,liu2024time,datta2025improving}. These properties make LLMs an appealing alternative to specialized graph models, as they offer a unified interface for solving different reasoning tasks with minimal task-specific redesign. This flexibility has motivated growing interest in LLM-based graph algorithm reasoning. However, the reasoning capacity of a single LLM is inherently constrained: as graph size and density increase, LLM accuracy on graph algorithm reasoning tasks declines sharply. These tasks require the model to track multi-hop dependencies, preserve structural consistency, and carry out multiple logical steps. As a result, directly applying a single LLM to increasingly large graphs is difficult to scale.

To mitigate this degradation, several strategies have been explored~\cite{r16,r17,r18,r19}. For example, GITA~\cite{wei2024gita} augments prompts with graph visualizations, while GraphAgent-Reasoner~\cite{r2} introduces a multi-agent system where a master agent coordinates a set of smaller agents. These studies suggest that adding structure to the reasoning process can improve performance beyond vanilla prompting. However, existing approaches still face substantial scalability challenges. Although they can achieve strong accuracy on dense and complex graphs, assigning one agent per node introduces substantial coordination costs. These costs grow quickly with graph size, making the framework expensive for large instances. Meanwhile, real-world graphs continue to grow in scale and complexity, often exceeding the effective reasoning capacity of a single LLM or a naively coordinated multi-agent system. Scalable coordination therefore remains important even as individual LLMs improve. This raises two key questions: (1) how can we enable effective reasoning over graphs that exceed current scalability limits, and (2) how can we obtain reliable answers without incurring prohibitive computational costs?

A natural approach is to distribute this work through graph decomposition. Intuitively, a planner partitions the graph, local agents solve subgraph-specific questions, and a master agent combines their outputs. However, the effectiveness of this divide-and-conquer design depends critically on the partition. Large regions can overload local reasoners, whereas excessive splitting creates more cross-region relationships to resolve. The appropriate decomposition also changes with the question. For example, checking connectivity requires reachability relations among boundary nodes, while cycle detection requires evidence that distinguishes a genuine cycle from a walk that reuses an edge. Graph topology and task requirements therefore jointly determine a useful partition. A single fixed strategy is poorly suited to these varying reasoning demands.

\begin{figure*}[t]
  \centering
  \includegraphics[width=\textwidth]{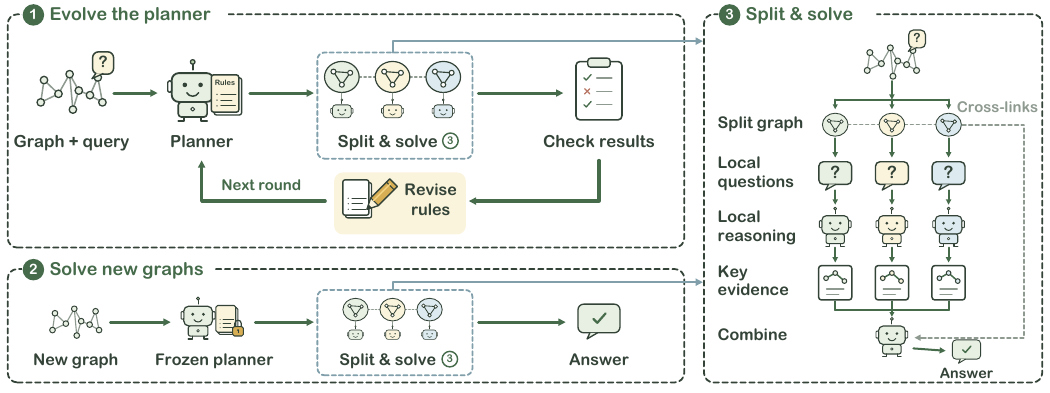}
  \caption{Overview of \ours. (1) Execution feedback evolves the planner's split skills. (2) Skills are then frozen for new graphs.  (3) With the split skills, we partition the graph and solve the questions by combining local evidence with cross-region links and reasoning over them together.}
  \label{fig:figure1}
\end{figure*}

Recent work on agent organization and experience reuse provides a basis for improving this planning decision. GPTSwarm optimizes computational graphs of agents, while AFlow searches over executable workflows~\cite{zhuge2024gptswarm,zhang2024aflow}. Voyager and Agent Workflow Memory retain reusable procedures from previous executions~\cite{wang2023voyager,wang2024awm}, and QueenBee Planner evolves skills for generating multi-agent communication structures~\cite{tian2026queenbee}. For graph reasoning, these advances motivate a more specific question: how can reusable skills improve the decomposition of the input graph? The partition determines the information assigned to local agents and the structural dependencies that the master agent must reconstruct. Improving this decision directly addresses the bottleneck introduced by divide-and-conquer reasoning.

We treat graph decomposition as a reusable planning skill that improves through execution feedback. Specifically, we introduce \ours, a recursively self-improving planner for scalable graph reasoning. Figure~\ref{fig:figure1} summarizes the framework in three parts. In (1), the planner splits and solves development graphs using its current partitioning skill. An evaluator records task outcomes and execution diagnostics, which guide skill revisions. Candidate revisions are evaluated against the incumbent, and accepted revisions guide the next round. In (2), the skill chosen through independent selection is frozen and used to generate plans for new graphs. Both stages use the shared split-and-solve pipeline in (3): the Graph Splitter selects partitioning operations and their parameters, the Question Describer generates subgraph-specific questions, and Local Reasoners produce the required evidence. The Master Agent then combines the extracted local evidence with cross-region links to answer the original query.

\ours connects refinement within a graph to improvement across graph instances. Structural recursion divides an overloaded region into smaller subproblems within one planning attempt. Skill evolution revises the reusable strategy that determines when and how this refinement occurs. This design addresses both sides of the scaling problem: keeping local workloads manageable and providing boundary evidence that the master agent can integrate effectively. Experiments across multiple graph tasks, datasets, and backbone LLMs also show that \ours consistently achieves top performance against existing baselines, with the advantages of decomposition becoming more pronounced as graph size and reasoning difficulty increase. Our main contributions are summarized as follows:
\begin{itemize}
\item We formulate task-aware graph decomposition as a reusable planning skill and develop a recursive execution-feedback loop that improves the skill without updating model weights.
\item We design a hierarchical reasoning pipeline that connects graph partitioning, subgraph-specific questions, local evidence, and global synthesis through preserved cross-region relationships.
\item We demonstrate strong performance across two LLM backbones, three graph tasks, and increasing graph sizes, and show how skill evolution and the individual system components contribute to reasoning accuracy.
\end{itemize}

\section{Related Work}\label{sec:related}
\subsection{Graph Algorithms and Structural Decomposition}
Classical graph algorithms provide exact solutions to many graph reasoning problems such as connectivity, cycle detection, and shortest-path~\cite{van1990graph,even2011graph,tarjan1972depth,tarjan1983data,madkour2017survey}. Specifically, graph partitioning and community detection organize graphs by structural properties such as within-region edge density~\cite{newman2006modularity}. These methods underpin graph decomposition and solution verification. For LLM-based reasoning, partitions must also account for the query and local reasoning difficulty. Compact regions can still overload local reasoners, while excessive splitting complicates global synthesis. \ours builds on these foundations by adapting decomposition to the graph and query through a reusable planning skill refined by execution feedback.

\subsection{Language Models for Graph Reasoning}
Graph neural networks and graph transformers learn representations of topology and attributes for downstream tasks~\cite{wu2020comprehensive,zhou2020graph,r26,r27,r28,r29}. LLM-based approaches explore natural language and other graph representations for reasoning. NLGraph evaluates graph problems expressed in natural language~\cite{r}, and GraphWiz develops an instruction-following model for graph computation~\cite{r1}. Talk Like a Graph studies graph encoding~\cite{fatemi2024talk}; GraphDO examines descriptive order~\cite{ge2025can}; and GITA combines visual and textual representations~\cite{wei2024gita}. These studies highlight the importance of graph representations. \ours addresses how to organize reasoning over this information: its planner assigns subgraph-specific questions to local agents and preserves the cross-region relationships needed for global synthesis. This organization becomes increasingly important as larger graphs introduce more structural dependencies.

\subsection{Multi-Agent Reasoning and Workflow Optimization}
Multi-agent LLM systems distribute work through specialized roles, coordinated exchanges, and shared intermediate results~\cite{r18,r19,r20}. GraphAgent-Reasoner applies this approach to graph problems through coordinated multi-agent reasoning~\cite{r2}. Other methods optimize the reasoning workflow. GPTSwarm represents agents as computational graphs and improves both node prompts and graph connectivity~\cite{zhuge2024gptswarm}. AFlow searches over code-represented workflows using execution feedback~\cite{zhang2024aflow}. These methods demonstrate the importance of agent organization. \ours focuses on partitioning the input graph for the current question, which determines local workloads and the dependencies that the master agent must reconstruct. A reusable skill improves this decision, while local reasoners and the master agent execute the plan.

\subsection{Agent Skills}
Agent skills encode reusable procedures and guidance that can be applied across tasks. Voyager acquires and composes behaviors through an executable skill library during open-ended exploration~\cite{wang2023voyager}. Agent Workflow Memory induces recurring routines from past trajectories and selectively supplies these workflows to guide subsequent actions~\cite{wang2024awm}. ExpeL extracts natural-language insights from task experience and recalls them when making future decisions~\cite{zhao2023expel}. These approaches retain experience as programs, workflows, or textual guidance that agents can reuse without updating model weights.

In \ours, the skill selects graph operators, controls partition granularity, and determines when to further divide a region. The same skill therefore produces different decompositions for different graph-query pairs. Experience improves the reusable planning procedure, while each input receives its own partition and local questions.

\subsection{Skill Evolution}
Feedback-driven methods improve agent behavior by connecting previous outcomes to subsequent decisions. Self-Refine iteratively revises an output using feedback generated by the same LLM~\cite{madaan2023selfrefine}. Reflexion converts task feedback into verbal reflections stored for later trials~\cite{shinn2023reflexion}. QueenBee Planner extends skill evolution to multi-agent communication design, distilling execution traces into reusable rules for generating temporal communication graphs with a frozen worker pool~\cite{tian2026queenbee}. Feedback refines outputs, memories, or agent interactions to improve subsequent decisions.

\ours applies skill evolution to task-aware graph decomposition. Each round links execution outcomes to partitioning choices, proposes a revised skill, and evaluates the resulting plans through the same reasoning pipeline. Accepted revisions guide subsequent rounds, while unsuccessful attempts remain available as feedback. Independent selection chooses a skill to freeze for use on new graphs. This connects experience across graph instances to improved planning decisions. Our round-wise analysis and ablations examine how skill evolution contributes to reasoning accuracy.

\section{The RSIGraph Framework}\label{sec:methods}
\ours combines hierarchical graph reasoning with a partitioning skill that improves through execution feedback. As shown in Figure~\ref{fig:figure1}, the Graph Splitter produces a task-aware decomposition, the Question Describer constructs subgraph-specific questions, and Local Reasoners generate the corresponding evidence. The Master Agent combines this evidence with cross-region information to produce the final answer. Feedback from this execution guides the next skill revision, improving how the problem is decomposed while keeping model weights fixed.

\subsection{Task-Aware Partition Planning}
The planner divides a graph into manageable subgraphs while preserving the relationships needed by the query. Given $G=(V,E)$, a query $\mathcal Q$, and an execution budget $B$, it generates a partition $\Pi=\{V_i\}_{i=1}^{n}$ into nonempty regions satisfying
\begin{equation}
 V=\bigcup_{i=1}^{n}V_i,\qquad V_i\cap V_j=\varnothing\quad(i\ne j).
\end{equation}
Each local graph $g^{(i)}=G[V_i]$ contains all edges internal to $V_i$. Edges connecting different regions are retained in $E_{\mathrm{inter}}$, so that
\begin{equation}\label{eq:edge_preservation}
 E=\left(\bigcup_{i=1}^{n}E_i\right)\,\dot\cup\,E_{\mathrm{inter}},
\end{equation}
where $E_i$ is the edge set of $g^{(i)}$ and $\dot\cup$ denotes a disjoint union. Node identifiers, edge directions, and weights are preserved whenever present. This decomposition preserves the complete graph structure while allowing local agents to process smaller inputs.

To combine local results, we define an interface between each subgraph and the rest of the graph. It includes the boundary $B_i$, consisting of cross-region edge endpoints within $V_i$, and query-specific nodes:
\begin{equation}
 \begin{split}
 B_i&=\{u\in V_i:u\text{ is incident to }E_{\mathrm{inter}}\},\\
 I_i&=B_i\cup(V_i\cap V_{\mathcal Q}),
 \end{split}
\end{equation}
where $V_{\mathcal Q}$ contains nodes specified by the query, such as a path's source and target. The Master Agent uses relationships among interface nodes to reconstruct the global solution.

An effective partition must account for both graph topology and the reasoning task. A region that is convenient for detecting a local cycle may separate nodes whose connection is central to a shortest-path query. Similarly, dividing a dense region into many small pieces reduces each agent's input but creates more relationships to resolve across regions. The planner therefore considers both the size of local regions and the information needed for global synthesis. This allows the decomposition to adapt to the structural requirements of different graph problems.

At evolution round $t$, the Graph Splitter is guided by a skill $p_t$ that specifies how to choose and configure partitioning operations. With fixed model parameters $\theta$, it generates a plan for the current graph and query:
\begin{equation}
 \begin{split}
 \pi_t&=\mathcal S_\theta(G,\mathcal Q,B;p_t),\\
 \Pi_t&=\operatorname{Execute}(\pi_t,G).
 \end{split}
\end{equation}
The planner chooses among identity, breadth-first and depth-first ordering, region growing, and degree ordering, and specifies partition counts and refinement parameters. Identity retains the complete graph when splitting is unnecessary. A deterministic executor applies the selected operation and checks node coverage and edge preservation. Skill evolution improves the planner's use of these operations while leaving their implementation and the model weights unchanged.

The plan $\pi_t$ determines one input's decomposition, whereas the skill $p_t$ guides planning across inputs. An overloaded region can be recursively split into smaller nonempty parts under depth and action limits. The planner records visited partitions to avoid repeating the same decomposition. If no decomposition satisfies the budget and structural constraints, the attempt is recorded as a planning failure; every valid plan must preserve all nodes and edges.

\subsection{Boundary-Aware Hierarchical Execution}
\subsubsection{Local task construction.}
Given the partition, the Question Describer translates the global query into a local request for each subgraph:
\begin{equation}
 q_t^{(i)}=\mathcal D(g_t^{(i)},I_{i,t};\mathcal Q).
\end{equation}
Each request specifies the evidence needed for the reasoning task. For connectivity, each region reports reachability among relevant interface nodes. For shortest paths, it reports local distances and path witnesses between those nodes. For cycle detection, it reports local cycles and boundary-path evidence with edge identities. Each request therefore targets the information needed to connect local reasoning to the original graph problem.

\subsubsection{Local reasoning and evidence extraction.}
A Local Reasoner solves the request for each region, and an extractor organizes its response into a structured evidence record:
\begin{equation}
 \begin{split}
 a_t^{(i)}&=\mathcal R_\theta(g_t^{(i)},q_t^{(i)}),\\
 z_t^{(i)}&=\mathcal E(a_t^{(i)};I_{i,t},\mathcal Q).
 \end{split}
\end{equation}
The extractor removes redundant explanation while retaining task-relevant relations, witnesses, and unresolved requests. The validator checks the format and graph consistency of supplied evidence, completeness and local shortest-path optimality are requirements on the Local Reasoner.

\subsubsection{Global synthesis.}
The Master Agent reconstructs the global answer from the local evidence and all retained cross-region edges:
\begin{equation}
 \mathcal A_t=\mathcal R_{\mathrm{master}}
 \left(\{z_t^{(i)}\}_{i=1}^{n_t},E_{\mathrm{inter},t};\mathcal Q\right).
\end{equation}
Specifically, it composes reachability relations for connectivity, compares routes assembled from local distances for shortest paths, and combines local and cross-region witnesses for cycle detection. Edge identities distinguish a valid undirected cycle from a traversal that simply follows the same edge in both directions. By retaining these connections, the boundary interface allows the Master Agent to combine local answers into a consistent global solution.

For example, for shortest paths with nonnegative weights, exact local shortest distances for all interface-node pairs, together with every cross-region edge, suffice to preserve the global optimum in the interface representation. A global route may leave and re-enter a region. For undirected cycle detection, the required witness is a closed original-graph path with no repeated vertex except its endpoints and no reused edge.

Each execution produces a trace $\tau_t$ containing the partition, requests, intermediate outputs, validation outcomes, final answer, and resource use. The trace connects decomposition choices to reasoning outcomes: local failures can motivate smaller regions, while synthesis failures can motivate clearer evidence or fewer cross-region dependencies. These observations guide the next skill revision.

\subsection{Recursive Skill Evolution}\label{sec:policy_evolution}
To improve partitioning across graph instances, recursive skill evolution converts execution experience into reusable planning guidance. Starting from an initial skill, the planner is evaluated on a development set $\mathcal D_{\mathrm{dev}}$ of graph-query-answer triples. Evaluation of a skill $p$ returns accuracy $A(p)$, invalid-plan count $I(p)$, and token cost $C(p)$. We rank skills by
\begin{equation}\label{eq:objective}
 J(p)=\big(A(p),-I(p),-C(p)\big)
\end{equation}
in lexicographic order. Accuracy takes priority; fewer invalid plans and lower token use break ties. Candidate and incumbent skills are compared on the same development inputs under the same execution settings.

At round $t$, feedback $F_t$ summarizes the incumbent's outcomes and execution traces. A compact development memory $M_t$ records attempted strategies, failure patterns, and accepted or rejected revisions. The evolution agent uses this accumulated experience to propose
\begin{equation}\label{eq:update}
 \widetilde p_{t+1}=\mathcal U_\theta(p_t,M_t,F_t).
\end{equation}
A revision can adjust operator selection, preferred region counts, or conditions for further refinement. The candidate is then evaluated through the same planning and execution pipeline. It replaces the incumbent when it improves the ordering in Eq.~\eqref{eq:objective}; otherwise, the incumbent is retained. Both outcomes enter the development memory, allowing later rounds to build on effective revisions and learn from unsuccessful attempts.

The evolving object is the reusable decomposition rule, which jointly controls local workloads and the evidence needed for global coordination. For example, repeated local failures motivate finer regions, while synthesis failures motivate fewer boundary dependencies. These observations become operator-selection and refinement rules that are tested through final-answer quality. Recursion couples policy revision with execution: each accepted rule changes the plans that generate the next feedback, while the graph operators and reasoning roles remain fixed.

Before deployment, an independent selection set compares the development winner with the initial skill. The selected skill and inference settings are frozen for evaluation. Algorithm~\ref{alg:code} summarizes the procedure.

\begin{algorithm}[t]
\caption{Skill Evolution and Deployment in \ours}
\label{alg:code}
\begin{algorithmic}[1]
\REQUIRE Initial skill $p_0$, development set $\mathcal D_{\mathrm{dev}}$, selection set $\mathcal D_{\mathrm{sel}}$, round budget $K$, execution budget $B$
\STATE Evaluate $p_0$; initialize development memory $M_0$
\FOR{$t=0,\ldots,K-1$}
\STATE Summarize scores, failures, and costs as $F_t$
\STATE Propose $\widetilde p_{t+1}$ using Eq.~\eqref{eq:update}
\STATE Evaluate $\widetilde p_{t+1}$ on $\mathcal D_{\mathrm{dev}}$
\STATE Retain the better skill under Eq.~\eqref{eq:objective}
\STATE Record the revision and decision in $M_{t+1}$
\ENDFOR
\STATE Select between $p_0$ and the development winner on $\mathcal D_{\mathrm{sel}}$
\STATE Freeze the selected skill $p^*$ and inference settings
\FOR{each evaluation input $(G,\mathcal Q)$}
\STATE Plan and validate a decomposition under $p^*$ and $B$
\STATE Construct local requests and collect structured evidence
\STATE Synthesize the answer using evidence and cross-region edges
\ENDFOR
\end{algorithmic}
\end{algorithm}

The retained skill guides the next round of planning, execution, feedback, and revision. Exact graph algorithms can provide development labels; evaluation answers are excluded from skill revision. The frozen skill generates graph- and query-specific plans without transferring feedback between evaluation instances. Planning experience is thus reused through the partitioning policy.

Successive rounds build on the improved skill: each accepted revision guides the executions that generate the next feedback. Earlier rounds can resolve broad decomposition failures, while later rounds target difficulties that remain under the improved skill. This process allows different graph structures and task difficulties to benefit at different stages. The round-wise analysis in Section~\ref{sec:experiments} examines the resulting accuracy trajectory, including intermediate fluctuations, while the ablations isolate the contribution of evolving the skill beyond the initial partitioning policy.

\subsection{Scaling Local Work and Global Coordination}
Scalable graph reasoning requires balancing local problem complexity with global coordination. Partitioning distributes graph information across agents and introduces planning and aggregation costs. For $n$ regions, execution cost is
\begin{equation}
 \begin{split}
 C_{\mathrm{exec}}={}&C_{\mathrm{plan}}+C_{\mathrm{split}}+C_{\mathrm{master}}\\
 &+\sum_{i=1}^{n}\left(C_{\mathrm{local}}^{(i)}+C_{\mathrm{extract}}^{(i)}\right).
 \end{split}
\end{equation}
Independent local calls can run in parallel, subject to available resources, while their token costs accumulate across regions. The amount of interface evidence determines the Master Agent's synthesis workload: connectivity and shortest-path tasks can require quadratically many relations in $|I_i|$ for a region. An effective plan must therefore keep local inputs manageable while limiting the complexity of cross-region coordination.

Specifically, skill evolution is a development-time investment reused across later queries through the frozen policy. The scaling objective couples local workload with interface complexity: a useful partition must ease local reasoning without overloading global synthesis.
\section{Experiments}\label{sec:experiments}

\subsection{Experimental Setup}\label{sec:datasets}
\subsubsection{Datasets.}

We evaluate \ours and the baselines on two benchmarks: NLGraph~\cite{r} and our NLGraph-extended dataset. NLGraph covers multiple tasks, including connectivity, cycle detection, and shortest-path reasoning. Specifically, it contains 3,762 queries: 2,232 connectivity queries on 224 graphs, 1,150 cycle-detection instances, and 380 shortest-path instances. Connectivity includes 352 easy, 1,200 medium, and 680 hard queries; cycle detection includes 150, 600, and 400 instances, respectively. Shortest path includes 180 Easy and 200 Hard instances. However, one limitation of existing datasets such as NLGraph is that they primarily contain relatively small graphs, which are easier for current LLM-based methods to encode and reason over~\cite{r,r1}. Larger graphs with more nodes, longer dependency chains, and denser structural interactions remain underrepresented in existing evaluations. Consequently, current benchmarks provide limited evidence of whether graph reasoning methods remain effective as graph size increases.

To address this limitation, we construct NLGraph-extended using the same graph generation procedure as NLGraph while increasing graph size. Specifically, NLGraph-extended contains an equal number of graphs in each of five size ranges: 0-20, 20-40, 40-60, 60-80, and 80-100 nodes. This balanced size distribution allows us to evaluate model behavior under increasingly demanding reasoning conditions as graphs grow. For the shortest-path and connectivity tasks, we additionally select target node pairs that are relatively far apart, requiring models to preserve long-range dependencies and perform more demanding multi-step reasoning. Together, these design choices increase task difficulty as graphs grow and provide a more suitable setting for evaluating scalability. Table~\ref{tab:dataset} provides further details.

\begin{table}[h]
\centering
\caption{Dataset statistics.}
\label{tab:dataset}
\setlength{\tabcolsep}{3pt}
\renewcommand{\arraystretch}{1.1}
\begin{adjustbox}{max width=\linewidth}\begin{tabular}{llrrr}
\toprule
Dataset&Task&Graphs&\shortstack{Nodes\\(per graph)}&\shortstack{Edges\\(per graph)}\\
\midrule
\multirow{3}{*}{NLGraph~\cite{r}}&Connectivity&224&4,651 (20.76)&16k (71.42)\\
&Cycle&1,150&24k (20.87)&24k (20.86)\\
&Shortest path&380&4,450 (11.71)&8,342 (21.95)\\
\midrule
\multirow{3}{*}{\shortstack[l]{NLGraph-\\extended}}&Connectivity&3,000&151k (50.33)&221k (73.67)\\
&Cycle&3,000&150k (50)&271k (90.33)\\
&Shortest path&1,500&76k (50.66)&197k (131.33)\\
\bottomrule
\end{tabular}\end{adjustbox}
\end{table}

\subsubsection{Models and baselines.}

We compare \ours against three categories of baselines: general prompting methods, including NLGraph-FewShot~\cite{r31} and NLGraph-CoT~\cite{r30}; graph ordering methods, represented by GraphDO~\cite{ge2025can}; and graph encoding methods, represented by Talk like a graph~\cite{fatemi2024talk}. We evaluate \ours and all baselines using two backbone models: GPT-OSS-120B and DeepSeek-V4.1-Flash. For skill evolution, we randomly sample six questions from the full dataset, irrespective of difficulty. We use separate held-out questions for testing.

\subsection{Results on NLGraph}
As shown in Table~\ref{tab:results_on_NLGraph}, \ours achieves the best overall performance across all three tasks with both backbone models. With GPT-OSS-120B, it reaches 100.00\% on connectivity, cycle detection, and shortest path. With DeepSeek-V4.1-Flash, it reaches 100.00\% on connectivity and cycle detection and 99.74\% on shortest path. 

Specifically, for hard questions, on connectivity problem with GPT-OSS-120B, NLGraph-FewShot and NLGraph-CoT obtain 98.24\% and 97.06\%, respectively, while \ours answers every query correctly. With DeepSeek-V4.1-Flash, \ours also achieves 100.00\% accuracy on this subset. For cycle detection, \ours reaches 100.00\% in every difficulty group with both backbones. It is the only method to achieve perfect accuracy across all difficulty groups with DeepSeek-V4.1-Flash. For shortest path, \ours attains 100.00\% accuracy with GPT-OSS-120B, again achieving the best overall performance. With DeepSeek-V4.1-Flash, it reaches 100.00\% on Easy and 99.50\% on Hard, outperforming NLGraph-CoT, GraphDO, and Talk like a graph. Together, these results demonstrate that \ours consistently delivers top performance across tasks, difficulty levels, and backbone models.

\begin{table*}[t]
\centering
\caption{Accuracy (\%) on the NLGraph dataset. Best results in bold.}
\label{tab:results_on_NLGraph}
\small
\setlength{\tabcolsep}{3pt}
\resizebox{\textwidth}{!}{\begin{tabular}{llrrrr@{\hspace{7pt}}rrrr}
\toprule
&&\multicolumn{4}{c}{GPT-OSS-120B}&\multicolumn{4}{c}{DeepSeek-V4.1-Flash}\\
\cmidrule(lr){3-6}\cmidrule(lr){7-10}
Task&Method&Easy&Medium&Hard&All&Easy&Medium&Hard&All\\
\midrule
\multirow{5}{*}{Connectivity}&NLGraph-FewShot&\textbf{100.00}&99.75&98.24&99.33&\textbf{100.00}&99.92&99.41&99.78\\
&NLGraph-CoT&\textbf{100.00}&99.67&97.06&98.92&\textbf{100.00}&99.92&99.71&99.87\\
&GraphDO (BFS-ZeroCoT)&\textbf{100.00}&99.92&\textbf{100.00}&99.96&\textbf{100.00}&\textbf{100.00}&\textbf{100.00}&\textbf{100.00}\\
&Talk like a graph (Incident-ZeroCoT)&\textbf{100.00}&\textbf{100.00}&\textbf{100.00}&\textbf{100.00}&\textbf{100.00}&\textbf{100.00}&\textbf{100.00}&\textbf{100.00}\\
&\ours&\textbf{100.00}&\textbf{100.00}&\textbf{100.00}&\textbf{100.00}&\textbf{100.00}&\textbf{100.00}&\textbf{100.00}&\textbf{100.00}\\
\midrule
\multirow{5}{*}{Shortest path}&NLGraph-FewShot&\textbf{100.00}&N/A$^*$&99.00&99.47&\textbf{100.00}&N/A$^*$&\textbf{99.50}&\textbf{99.74}\\
&NLGraph-CoT&\textbf{100.00}&N/A$^*$&99.50&99.74&99.44&N/A$^*$&99.00&99.21\\
&GraphDO (BFS-ZeroCoT)&99.44&N/A$^*$&\textbf{100.00}&99.74&99.44&N/A$^*$&99.00&99.21\\
&Talk like a graph (Incident-ZeroCoT)&\textbf{100.00}&N/A$^*$&\textbf{100.00}&\textbf{100.00}&\textbf{100.00}&N/A$^*$&99.00&99.21\\
&\ours&\textbf{100.00}&N/A$^*$&\textbf{100.00}&\textbf{100.00}&\textbf{100.00}&N/A$^*$&\textbf{99.50}&\textbf{99.74}\\
\midrule
\multirow{5}{*}{Cycle}&NLGraph-FewShot&\textbf{100.00}&\textbf{100.00}&99.50&99.83&\textbf{100.00}&99.83&99.75&99.83\\
&NLGraph-CoT&\textbf{100.00}&\textbf{100.00}&\textbf{100.00}&\textbf{100.00}&\textbf{100.00}&\textbf{100.00}&99.75&99.91\\
&GraphDO (BFS-ZeroCoT)&\textbf{100.00}&99.83&\textbf{100.00}&99.91&\textbf{100.00}&99.83&99.75&99.83\\
&Talk like a graph (Incident-ZeroCoT)&\textbf{100.00}&99.67&98.25&99.22&\textbf{100.00}&99.33&99.50&99.48\\
&\ours&\textbf{100.00}&\textbf{100.00}&\textbf{100.00}&\textbf{100.00}&\textbf{100.00}&\textbf{100.00}&\textbf{100.00}&\textbf{100.00}\\
\bottomrule
\end{tabular}}
\par\vspace{2pt}
\begin{minipage}{\textwidth}
$^*$NLGraph does not include medium questions for shortest path.
\end{minipage}
\end{table*}

\subsection{Results on NLGraph-extended}

As shown in Table~\ref{tab:results}, \ours continues to achieve the best overall performance across all three tasks with both backbone models. NLGraph-extended contains larger graphs, with the 60-80 and 80-100 node groups posing greater reasoning challenges than the Hard instances in NLGraph. Despite this increased difficulty, \ours maintains 100.00\% connectivity accuracy across every size group with both backbones. For cycle detection, \ours is the only method to maintain 100\% accuracy across all size groups with DeepSeek-V4.1-Flash and above 99.5\% with GPT-OSS-120B. Specifically, on 80--100-node graphs, the strongest baseline achieves only 96.50\% with GPT-OSS-120B, giving \ours a gain of 3.17 percentage points.

The strongest separation appears in shortest-path reasoning as graphs grow. On 80-100-node graphs with GPT-OSS-120B, NLGraph-FewShot, NLGraph-CoT, and GraphDO fall to 46.33\%, 49.33\%, and 40.00\%, respectively. Talk like a graph reaches 76.33\%, and \ours raises accuracy to 80.33\%, a further 4-point gain over the strongest baseline. \ours also leads on 40-60- and 60-80-node graphs with 94.67\% and 89.00\%, respectively, and solves every instance in the two smallest size groups.

Experiments with DeepSeek-V4.1-Flash show the same advantage. \ours reaches 98.67\%, 96.67\%, and 93.00\% in the three largest size groups, exceeding the strongest corresponding baseline scores of 95.33\%, 96.33\%, and 92.00\%. On 80--100-node graphs, it also exceeds NLGraph-FewShot by 10.67 percentage points and NLGraph-CoT by 7.67 percentage points.

\subsection{Performance across Evolution Rounds}\label{sec:evolution_rounds}
\begin{figure}[h]
\centering
\includegraphics[width=0.72\linewidth]{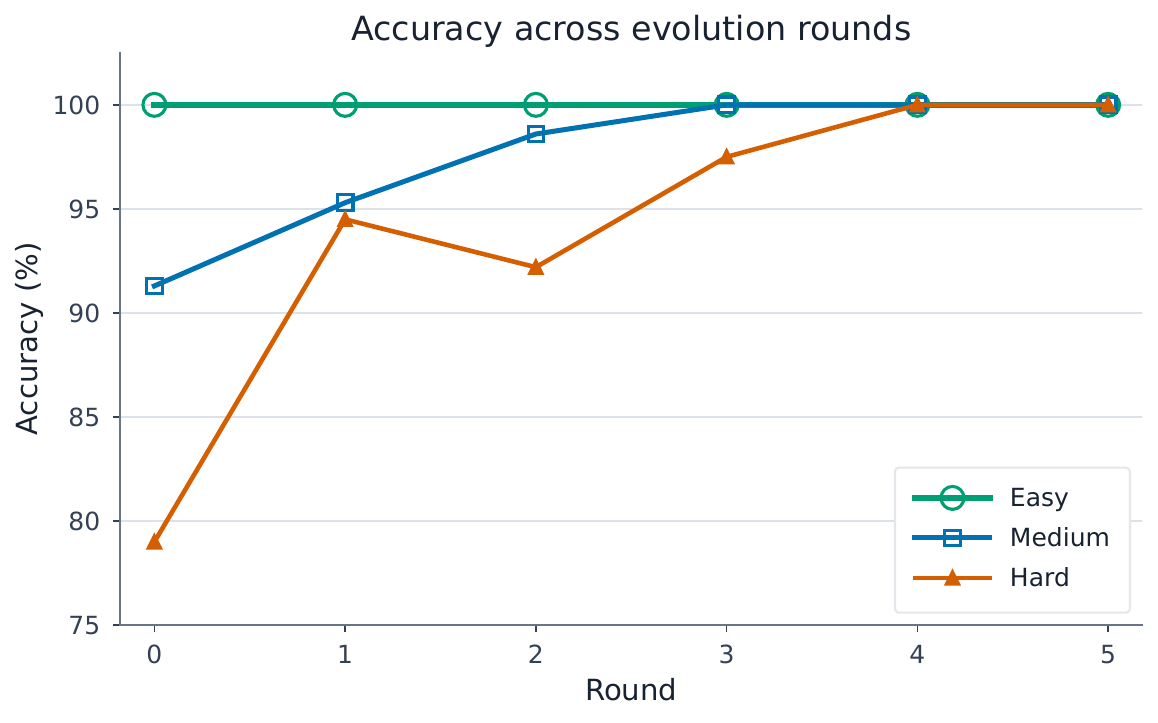}
\caption{\ours accuracy on held-out datasets increases with more rounds.}
\label{fig:evolution_accuracy}
\end{figure}

To examine how recursive skill evolution improves graph reasoning, we track \ours with DeepSeek-V4.1-Flash from round 0 to round 5. Round 0 uses the initial skill, and subsequent rounds refine the planner's partitioning skill using execution feedback while keeping the underlying model weights fixed. Figure~\ref{fig:evolution_accuracy} reports accuracy on the same held-out evaluation sets, grouped into Easy, Medium, and Hard.

\begin{table*}[t]
\centering
\caption{Accuracy (\%) on the NLGraph-extended dataset. Best results in bold.}
\label{tab:results}
\small
\setlength{\tabcolsep}{3pt}
\resizebox{\textwidth}{!}{\begin{tabular}{llrrrrr@{\hspace{7pt}}rrrrr}
\toprule
&&\multicolumn{5}{c}{GPT-OSS-120B}&\multicolumn{5}{c}{DeepSeek-V4.1-Flash}\\
\cmidrule(lr){3-7}\cmidrule(lr){8-12}
Task&Method&$\leq 20$&20--40&40--60&60--80&80--100&$\leq 20$&20--40&40--60&60--80&80--100\\
\midrule
\multirow{5}{*}{Connectivity}&NLGraph-FewShot&\textbf{100.00}&98.67&99.67&99.67&99.17&\textbf{100.00}&\textbf{100.00}&\textbf{100.00}&99.67&\textbf{100.00}\\
&NLGraph-CoT&\textbf{100.00}&99.50&\textbf{100.00}&99.83&99.00&\textbf{100.00}&\textbf{100.00}&\textbf{100.00}&99.83&99.83\\
&GraphDO (BFS-ZeroCoT)&99.83&97.67&99.83&99.83&99.83&\textbf{100.00}&\textbf{100.00}&\textbf{100.00}&\textbf{100.00}&99.83\\
&Talk like a graph (Incident-ZeroCoT)&\textbf{100.00}&\textbf{100.00}&\textbf{100.00}&\textbf{100.00}&\textbf{100.00}&\textbf{100.00}&\textbf{100.00}&\textbf{100.00}&\textbf{100.00}&\textbf{100.00}\\
&\ours&\textbf{100.00}&\textbf{100.00}&\textbf{100.00}&\textbf{100.00}&\textbf{100.00}&\textbf{100.00}&\textbf{100.00}&\textbf{100.00}&\textbf{100.00}&\textbf{100.00}\\
\midrule
\multirow{5}{*}{Shortest path}&NLGraph-FewShot&98.67&85.67&63.00&59.00&46.33&99.00&97.00&90.00&89.67&82.33\\
&NLGraph-CoT&97.67&84.33&61.67&63.33&49.33&97.67&94.00&90.67&91.33&85.33\\
&GraphDO (BFS-ZeroCoT)&99.00&84.00&66.33&61.00&40.00&99.67&98.67&94.00&94.33&85.67\\
&Talk like a graph (Incident-ZeroCoT)&99.67&98.33&91.33&88.67&76.33&99.33&98.33&95.33&96.33&92.00\\
&\ours&\textbf{100.00}&\textbf{100.00}&\textbf{94.67}&\textbf{89.00}&\textbf{80.33}&\textbf{100.00}&\textbf{100.00}&\textbf{98.67}&\textbf{96.67}&\textbf{93.00}\\
\midrule
\multirow{5}{*}{Cycle}&NLGraph-FewShot&\textbf{100.00}&99.83&99.50&98.67&93.83&\textbf{100.00}&\textbf{100.00}&99.50&99.17&97.00\\
&NLGraph-CoT&\textbf{100.00}&\textbf{100.00}&99.00&96.17&95.17&\textbf{100.00}&\textbf{100.00}&99.33&98.33&97.50\\
&GraphDO (BFS-ZeroCoT)&\textbf{100.00}&99.50&98.00&97.33&96.50&\textbf{100.00}&99.83&\textbf{100.00}&99.50&99.50\\
&Talk like a graph (Incident-ZeroCoT)&\textbf{100.00}&99.33&94.17&92.50&93.67&99.83&99.00&98.83&98.50&98.50\\
&\ours&\textbf{100.00}&\textbf{100.00}&\textbf{99.83}&\textbf{100.00}&\textbf{99.67}&\textbf{100.00}&\textbf{100.00}&\textbf{100.00}&\textbf{100.00}&\textbf{100.00}\\
\bottomrule
\end{tabular}}
\end{table*}

The three curves reveal different refinement needs across difficulty levels. Easy remains at 100\% throughout. Medium improves from 91.3\% at round 0 to 95.3\% and 98.6\% in the next two rounds, reaching 100\% at round 3. Hard shows the largest immediate gain, rising from 79.0\% to 94.5\% after one round, an increase of 15.5 percentage points. Its trajectory is not monotonic: accuracy falls to 92.2\% at round 2, then recovers to 97.5\% at round 3 and reaches 100\% at round 4. All three groups sustain 100\% through round 5. Overall, evolution yields gains of 8.7 percentage points on Medium and 21.0 points on Hard, with the harder instances requiring one additional round to reach perfect accuracy.

These trajectories highlight the value of continued feedback-driven refinement. The temporary decline on Hard shows that an intermediate skill revision need not improve every difficulty group, while later revisions recover the lost accuracy and resolve the remaining errors. In \ours, execution feedback is distilled into reusable guidance for choosing partitioning operators, selecting region counts, and deciding when to refine a decomposition. This guidance helps the planner organize local reasoning around the graph structure and the question. With model weights unchanged, the strongest gains emerge on the difficult instances where the initial skill is least effective, demonstrating the value of improving how the reasoning task is decomposed.

\begin{figure*}[t]
\centering
\includegraphics[width=\textwidth]{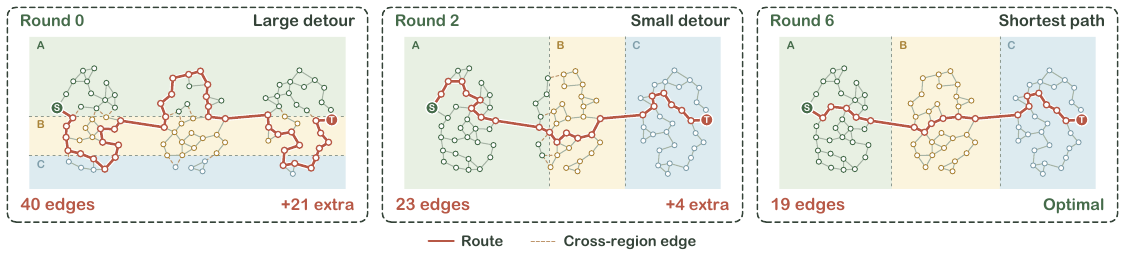}
\caption{Shortest-path case study on a fixed 100-node graph.}
\label{fig:shortest_path_case}
\end{figure*}

\subsection{Ablation Study}\label{sec:ablations}
To assess component contributions, we evaluate three variants on NLGraph cycle detection with DeepSeek-V4.1-Flash. These are interventions within the hierarchical pipeline: w/o Decomposition retains that execution context, whereas NLGraph-CoT uses a standalone full-graph prompt. The ablations measure how partitioning, evolution, and local evidence jointly support this pipeline; Table~\ref{tab:results_on_NLGraph} compares the complete system against standalone baselines. As shown in Table~\ref{tab:ablation_cycle}, the full system achieves 100\% accuracy on easy, medium, and hard. All variants retain perfect accuracy on easy, but removing any component reduces performance on medium and hard, showing that the benefits of the complete system become more pronounced as reasoning difficulty increases.

The largest performance drop occurs when graph decomposition is removed. Medium accuracy falls to 88.0\% and hard accuracy to 70.8\%, decreases of 12.0 and 29.2 percentage points, respectively. The substantially larger loss on hard highlights the importance of dividing complex graph instances into manageable subgraphs to reduce the reasoning burden on individual agents.

Skill evolution delivers a further substantial gain beyond the initial partitioning policy. Using the initial skill and original planner yields 91.2\% on medium and 79.0\% on hard. The evolved system raises these scores by 8.8 and 21.0 percentage points to 100\%. These improvements demonstrate that the quality of the partitioning policy directly affects reasoning accuracy: refining that policy through execution feedback strengthens performance even when graph decomposition is already available.

Removing local reasoning also reduces accuracy to 94.7\% on medium and 85.0\% on hard, losses of 5.3 and 15.0 percentage points. This gap demonstrates the importance of explicit local evidence for the master agent's global synthesis. Together, these results establish the complementary roles of the three components: decomposition reduces local graph complexity, evolution improves the partitioning policy, and local reasoning provides the evidence needed to construct a correct global answer.

\begin{table}[h]
\centering
\caption{Component ablations of \ours on NLGraph.}
\label{tab:ablation_cycle}
\begin{adjustbox}{max width=\linewidth}\begin{tabular}{lrrr}
\toprule
Method&Easy&Medium&Hard\\
\midrule
\ours w/o Decomposition&100.0&88.0&70.8\\
\ours w/o Evolution&100.0&91.2&79.0\\
\ours w/o Local Reasoning&100.0&94.7&85.0\\
\ours&\textbf{100.0}&\textbf{100}&\textbf{100}\\
\bottomrule
\end{tabular}\end{adjustbox}
\end{table}

\subsection{Case Study}\label{sec:shortest_path_case}
To illustrate the planning objective of \ours, Figure~\ref{fig:shortest_path_case} presents a shortest-path problem on a fixed graph with 100 nodes and 131 unit-weight edges. The task is to find the shortest path from node 3 to node 92. The constructed round-0 candidate follows a 40-edge detour, while the round-2 candidate reduces the route to 23 edges. Both are valid paths, but they contain 21 and 4 extra edges, respectively. The final panel shows a 19-edge answer returned by DeepSeek-V4.1-Flash from the complete adjacency list and independently verified by breadth-first search.

The partitions expose the structural differences behind this illustration. From left to right, the largest local region shrinks from 45 to 41 to 34 nodes, while the number of cross-region edges falls from 23 to 7 to 2. Relative to the initial partition, the final partition reduces the largest local workload by 24.4\% and the number of cross-region edges by 91.3\%, while preserving every node and edge. It therefore combines smaller local problems with a substantially simpler interface for global coordination.

These two improvements address complementary reasoning demands. Compact regions reduce the graph information that each local agent must process, while fewer inter-region connections simplify the master agent's integration of local results. The final partition makes the local path segments and their global composition explicit. This case illustrates the goal of recursive planning: organizing the same graph problem into subproblems that are easier to solve locally and combine into a correct global answer.

\section{Conclusion}\label{sec:conclusion}
In this work, we proposed \ours, a recursively self-improving planner that treats graph decomposition as a reusable agent skill. The planner adapts partitions to graph topology and the query, assigns subgraph-specific questions to local reasoners, and preserves cross-region information for global synthesis. Execution feedback refines the partitioning skill across rounds while model weights remain fixed. This hierarchical design reduces each agent's reasoning burden while preserving the information needed for the final answer.

Experiments on NLGraph and NLGraph-extended with GPT-OSS-120B and DeepSeek-V4.1-Flash demonstrate strong performance across tasks. Evolution yields larger gains on harder cases, and ablations establish the complementary roles of decomposition, skill evolution, and local reasoning. Future work will also examine accuracy-cost tradeoffs at matched budgets, evolution stability, and transfer to larger, structurally different graphs.

\newpage

{\small
\bibliographystyle{plain}
\bibliography{sample}
}
\end{document}